\pdfoutput=1
\documentclass[11pt]{article}

\usepackage[preprint]{acl}

\usepackage{times}
\usepackage{latexsym}
\usepackage[T1]{fontenc}
\usepackage[utf8]{inputenc}
\usepackage{microtype}
\usepackage{inconsolata}
\usepackage{pifont}
\usepackage{graphicx}
\usepackage{amsmath}
\usepackage{amssymb}
\usepackage{algorithm}
\usepackage{algpseudocode}
\usepackage{booktabs}
\usepackage{multirow}
\usepackage{array}
\usepackage{enumitem}
\usepackage{subcaption}
\usepackage[most]{tcolorbox}
\usepackage{enumitem}
\newtcolorbox[auto counter]{backwardprompt}[1][]{
    enhanced,
    float,
    floatplacement=!t,
    colback=white,
    colframe=green!40!black,
    arc=10pt,
    fonttitle=\bfseries\scriptsize,
    boxrule=1.5pt,
    title={Box~\thetcbcounter: Prompt for Backward Failure Attribution},
    colbacktitle=green!40!black,
    attach boxed title to top left={xshift=5mm, yshift=-3mm},
    boxed title style={
        colframe=green!40!black,
        sharp corners=southwest
    },
    #1
}

\usepackage{xurl}
\usepackage{cleveref}
\newcolumntype{L}[1]{>{\raggedright\arraybackslash}p{#1}}
\usepackage{xcolor,pifont}
\definecolor{cycle2}{RGB}{106, 191, 0}
\definecolor{cycle3}{RGB}{191, 0, 0}
\newcommand{\cmark}{\textcolor{cycle2}{\ding{52}}}
\newcommand{\xmark}{\textcolor{cycle3}{\ding{56}}}
\usepackage{listings}
\lstdefinestyle{promptstyle}{
  basicstyle=\footnotesize\ttfamily,
  breaklines=true,
  breakatwhitespace=false,
  columns=fullflexible,
  keepspaces=true,
  frame=single,
  numbers=none,
  showstringspaces=false,
  literate={`}{\textasciigrave}1
}

\newif\ifshowrevisions
\showrevisionsfalse
\DeclareRobustCommand{\revised}[1]{%
  \ifshowrevisions{\color{blue}%
    \hypersetup{citecolor=blue,linkcolor=blue,urlcolor=blue}#1}%
  \else#1\fi}
\DeclareRobustCommand{\redrevision}[1]{%
  \ifshowrevisions\textcolor{red}{#1}\else#1\fi}
\newif\ifpapercitations
\AddToHook{cmd/NAT@sort@cites/before}{\global\papercitationstrue}
\AddToHook{cmd/nocite/before}{\global\papercitationstrue}

\title{\revised{\texttt{Forth-and-Back}}: \revised{Experiential Learning for Self-Evolving Agents}\\through Back-propagated Failure Attribution}

\author{
Jiaxi Li$^1$, Huaqin Zhao$^1$, Zhisheng Qi$^1$, Haowen Xu$^1$, Bing He$^2$\\
\textbf{Zhongzhi Li$^1$, Ninghao Liu$^1$, Yu Wang$^1$, Jin Lu$^1$}\\
$^1$University of Georgia \quad 
$^2$Georgia Institute of Technology
}

\begin{document}

\maketitle

\begin{abstract}
\revised{Self-evolving large language model (LLM) agents can improve across tasks by reusing lessons from past executions. Successful trajectories reveal reusable behaviors, while failures expose weaknesses in skills and action choices.}
However, existing approaches primarily distill successful trajectories or analyze failures holistically, without tracing errors to their root causes or examining how they propagate across execution steps, which limits \redrevision{targeted skill refinement and obtaining fine-grained failure experience}.
To address these limitations, we propose \texttt{Forth-and-Back}, \revised{an \redrevision{experiential} learning framework for self-evolving agents. \texttt{Forth-and-Back} induces reusable skills from successful trajectories and traces failures backward through execution steps to identify their root causes. Then it uses these attributions to repair defective skills and distill failure experiences that guide future skill invocations and primitive actions.}
%
\revised{Over the strongest baselines, \texttt{Forth-and-Back} gains up to 10.3 percentage points in task success on \redrevision{WebArena-verified} and \redrevision{12.0 and 7.9 points} in task and scenario completion on AppWorld. Backward stepwise tracing also leads to higher downstream success rates.}
The code is available at \revised{\href{https://github.com/plusnli/Forth-and-Back}{Code}}.
\end{abstract}

\section{Introduction}\label{sec:intro}
\vspace{-1ex}
\revised{Recent advances in large language model (LLM) agents have demonstrated remarkable capabilities across diverse applications, including web navigation~\cite{he2024webvoyager, chae2025web}, software engineering~\cite{yang2024swe, merrill2026terminal, li2026recursive, li2026long}, and scientific discovery~\cite{wang2023scientific, li2026self}.}
However, success on individual tasks does not necessarily translate into continuous improvement across tasks. Achieving such improvement requires agents to accumulate experience and adapt their behaviors over time, motivating growing interest in self-evolving agents that learn from past interactions to enhance future performance~\citep{fang2025comprehensive, gao2026a}.
\revised{Experiential learning allows agents to acquire reusable skills and improve how they select and execute actions by drawing on past interactions with their environments.}


\begin{figure}[t!]
    \centering
    \includegraphics[width=0.5\textwidth]{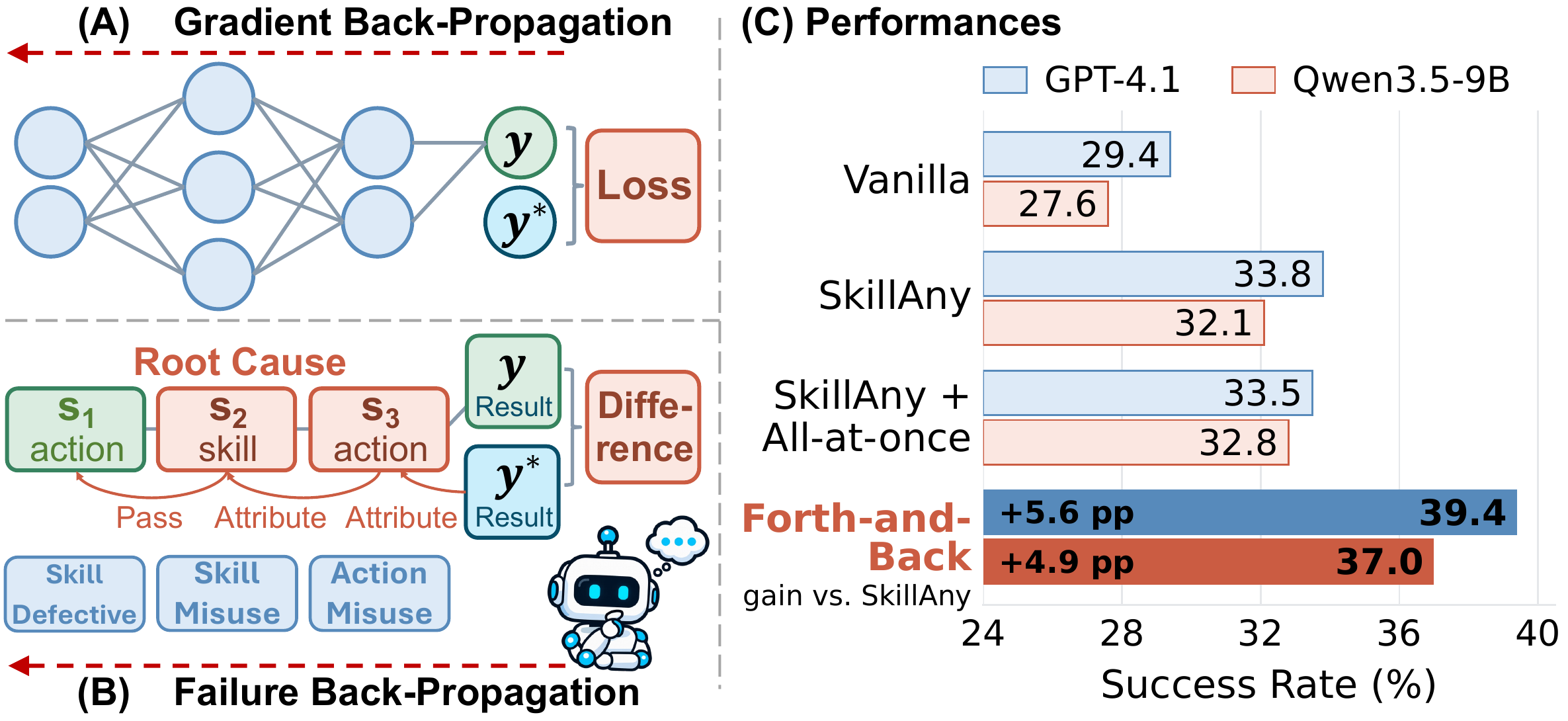}
    \caption{Motivation for \revised{\texttt{Forth-and-Back}}. \textbf{(A)} Gradient backpropagation inspires \textbf{(B)} stepwise back-propagated failure attribution for targeted skill and action correction. \textbf{(C)} \revised{Our method improves success rates.}
    }
    \label{fig-motivation}
    \vspace{-3ex}
\end{figure}
\revised{Existing approaches can be grouped into three lines according to how past experiences are transformed into reusable capabilities.}
The first line focuses on \textbf{experience-based learning}~\cite{shinn2023reflexion, zhao2024expel, wang2025agent, liu2025contextual}, which distills execution trajectories
and feedback into natural-language reflections or memories.
However, such experiences primarily serve as guidance rather than executable procedures, requiring agents to reconstruct concrete actions during subsequent tasks. 
The second line explores \textbf{programmatic skill induction}~\revised{\cite{wang2025inducing, li2026skillanyonlineskilllearning}}, which abstracts historical trajectories into reusable workflows or skill scripts across tasks, yet may still contain implementation errors or be invoked under inappropriate conditions.
The third line focuses on \textbf{feedback-guided skill evolution}~\cite{hu2026skillbrew, deng2026defa, skillforge2026}, which leverages execution failures to identify weaknesses and refine skills. However, existing approaches often analyze failures holistically, without tracing how errors originate and propagate across execution steps, limiting fine-grained \redrevision{and} targeted skill refinement.


To address these limitations, we draw inspiration from gradient backpropagation, which computes the discrepancy between predicted and ground-truth outcomes and propagates error signals backward to identify how earlier computations contribute to the error (i.e., the gradient). Similarly, we examine discrepancies between expected and observed execution outcomes and conduct agentic reasoning backward to attribute failures to their root causes, as illustrated in Figure~\ref{fig-motivation} A/B.
\revised{Applying this intuition to learning from failure presents two key challenges.}
\ding{182} \textbf{How can we identify failure root causes across interdependent agent actions?} Unlike differentiable neural networks, agentic workflows involve discrete decisions, where early mistakes may manifest only after multiple subsequent steps. 
To address this, we introduce back-propagated failure attribution, which propagates semantic failure states and iteratively updates them through stepwise backward reasoning, identifying the earliest attributable step.
\revised{\textbf{\ding{183} How can agents turn attributed failures into reusable experience?}} Failures may stem from defective skills, inappropriate skill invocations, or incorrect primitive actions, requiring different forms of correction. \revised{To address this, we develop attribution-guided learning, which repairs defective skills and records reusable guidance on when to invoke a skill or how to select and execute a primitive action in similar situations.}
\revised{\texttt{Forth-and-Back} combines these mechanisms with skill induction from successful trajectories. On WebArena-verified, it improves over the strongest baseline by 5.6 and 4.9 percentage points for closed- and open-source models respectively, as shown in Figure~\ref{fig-motivation}C.}
Our contributions are summarized as follows.
\begin{itemize}[leftmargin=*, itemsep=0pt]
    \item \textbf{Back-propagated Failure Attribution.} We propose a stepwise backward agentic reasoning framework that traces failure propagation through agent execution trajectories to identify decisive error steps and their attribution chains.
    \item \revised{\textbf{Learning from Attributed Failures.} We turn attributed failures into reusable guidance for skill invocations and primitive actions, and use the identified causes to repair defective skills.}
    \item \revised{\textbf{Strong Empirical Results.} \texttt{Forth-and-Back} outperforms the evaluated skill-learning baselines on WebArena-verified and AppWorld. On WebArena-verified, backward attribution also yields higher downstream task success than alternative strategies.}
\end{itemize}

\begin{figure*}[t!]
    \centering
    \includegraphics[width=\linewidth]{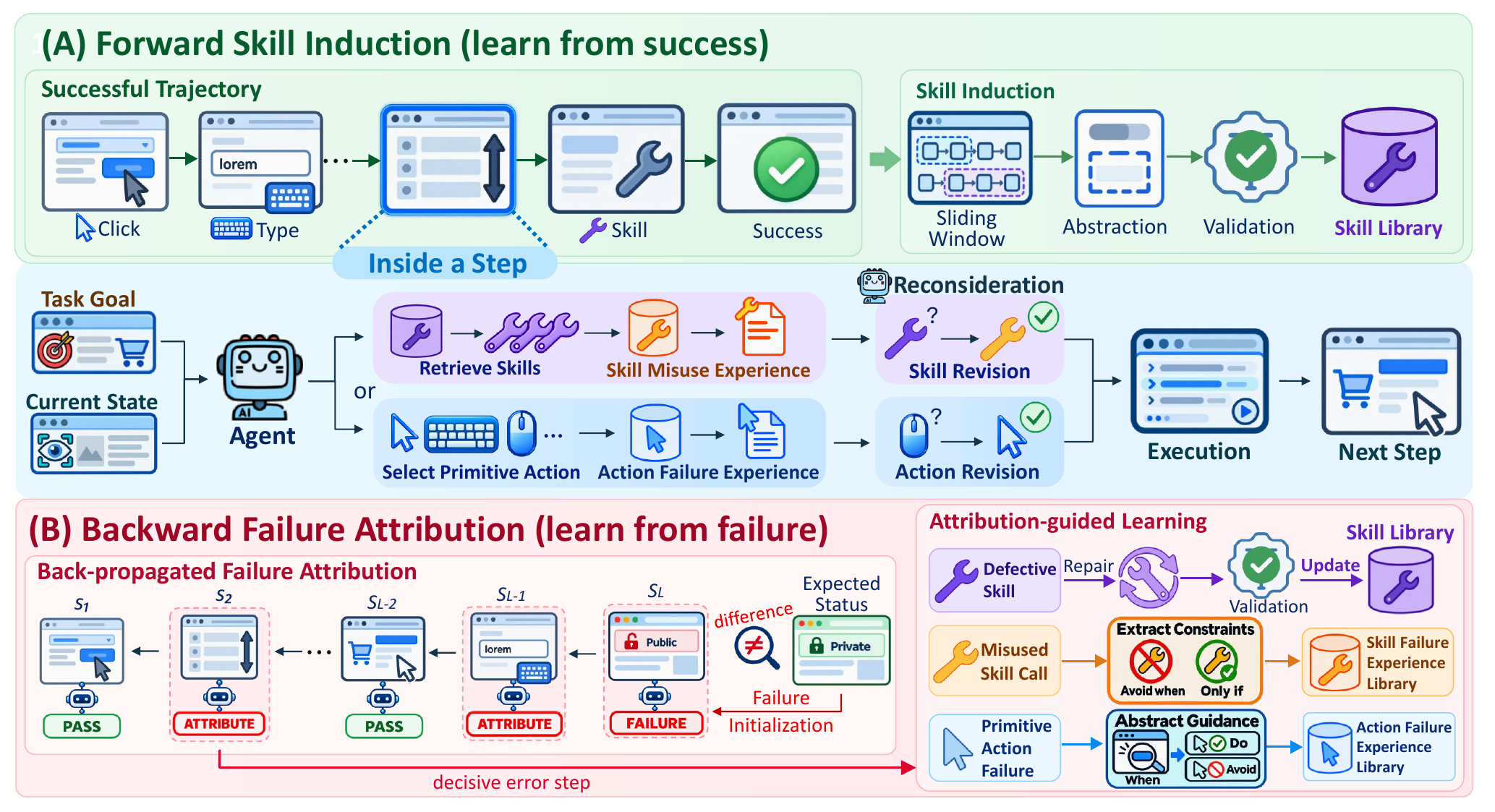}
    \caption{Overview of the \revised{\texttt{Forth-and-Back}} framework. The shared \redrevision{agentic} workflow executes primitive actions or reusable skills. \textbf{(A) Forth Skill Induction} extracts and validates skills from successful trajectories for future reuse. \textbf{(B) Backward Failure Attribution} traces failures to identify the earliest attributable error and guide \redrevision{skill repair} or the acquisition of reusable failure experiences. Together, the two processes enable continuous agent self-evolution.}
    \label{fig-framework}
    \vspace{-3ex}
\end{figure*}

\newpage
\section{Related Work}\label{sec:related_work}
\vspace{-1.5ex}
\textbf{Skill Evolution for LLM Agents.}
Language agents can improve over time by turning prior executions into reusable capabilities and continually extending those capabilities as they encounter new tasks~\citep{qian2024investigate, yu2025polyskill, ouyang2026skillos, ouyang2026reasoningbank, wang2026skillorchestra, yang2025automated, lu2026contractskill, wei2026evo}.
Early approaches retain procedural knowledge in natural language and adapt the agent without updating its parameters, such as through verbal reflection~\citep{shinn2023reflexion} or distilled experience and trajectory memory~\citep{zhao2024expel, zheng2024synapse}.
Later work gives reusable knowledge more operational representations, such as natural-language workflows~\citep{wang2025agent}, executable programs~\citep{wang2025inducing}, and experiences retrieved to guide the current decision~\citep{liu2025contextual, pmlr-v235-wang24az}.
Complementary studies examine how skills should be proposed, organized, and maintained~\citep{zhou2025proposeragentevaluator, li2025mits, zheng2025skillweaver}, as well as how learned skills can be reused across tasks, environments, or agents~\citep{wang2026webxskill, jiang2026xskill, wang2026skillx}.
\revised{Our method instead uses failure attribution to repair defective skills and distill reusable failure experiences across tasks.}

\textbf{Failure Attribution and Agentic Auditing.}
Failure attribution identifies the decisions responsible for an unsuccessful execution, a difficult problem when early errors surface only after many downstream actions. 
Who\&When~\citep{zhang2025whowhen} shows that identifying the responsible agent does not guarantee precise step localization.
Existing studies further cover multi-agent failure taxonomies~\cite{cemri2025mast}, human-annotated execution errors, controlled multimodal fault injection~\cite{liu2026whowhenpro}, and failure detection~\citep{deshpande2025trail, chen2026traceelephant, sharma2026willful, min2026tracedance}.
Methods infer responsibility from repeated executions~\citep{ge2025famas}, counterfactual replay and fault injection~\citep{zhang2025agentracer}, verified execution constraints~\citep{barke2026agentrx}, or graph-based representations and causal analysis of execution dependencies~\citep{wang2026chief, yang2026cegagent, zhao2026grade, zhao2026catchbench, wang2026flat, bakish2026adaptive, chang2026noisy}.
Our method instead back-propagates each semantic failure through the trajectory and uses its earliest attributable step to repair a skill or record reusable mis-reuse experiences for both skills and primitive actions.


\section{Preliminaries}\label{sec:preliminary}


\textbf{Agentic Workflows.}
Following existing agentic workflows~\cite{oh-etal-2026-uncertainty, jiang2025adaptation, ICLR2025_aflow}, an agent executes a task through a predefined set of primitive action types $\mathcal A$, such as clicking, typing, and scrolling in web environments, or executing commands and editing files in coding environments. A primitive action $a\in\mathcal A$ is instantiated with concrete arguments $\mathbf z$ to form an executable call $a(\mathbf z)$.

Skills encapsulate sequences of primitive actions into reusable executable functions. Each skill $s\in\mathcal S$ is represented as
$s=(s^{\mathrm{name}},s^{\mathrm{desc}},s^{\mathrm{body}})$,
where $\mathcal S$ is the skill library,
$s^{\mathrm{name}}$ is its function name,
$s^{\mathrm{desc}}$ as its natural-language description,
and $s^{\mathrm{body}}$ as its executable body composing primitive actions from $\mathcal A$.
A skill call $s(\mathbf z)$ executes this body with the supplied arguments $\mathbf z$.

Given a task instruction $q$ and an initial observation $\mathbf o_0$, the agent initializes its reasoning state $\mathbf s_0$. At step $l$, it generates a reasoning rationale $\mathbf r_l$, selects an executable action $\mathbf a_l$ (either a primitive action call or a skill call), receives observation $\mathbf o_l$ from execution, and updates its reasoning state:
\[
\begin{aligned}
(\mathbf r_l,\mathbf a_l)
&= \mathcal F^{\mathrm{Reason}}
(\mathbf s_{l-1};\mathcal A,\mathcal S, q),\\
(\mathbf e_l,\mathbf o_l)
&= \mathcal F^{\mathrm{Env}}(\mathbf e_{l-1},\mathbf a_l),\\
\mathbf s_l
&= \mathcal F^{\mathrm{State}}
(\mathbf s_{l-1},\mathbf r_l,\mathbf a_l,\mathbf o_l),
\end{aligned}
\]
where $\mathbf e_l$ denotes the environment state. A skill call executes its entire body before returning $\mathbf o_l$ and therefore constitutes one workflow step. Execution produces an ordered trajectory
$\tau=[(\mathbf r_l,\mathbf a_l,\mathbf o_l)]_{l=1}^{L}$
of length $L$ and concludes with a final answer $y$.

\textbf{Forth Skill Induction.}
As illustrated in Figure~\ref{fig-framework}(A), the forward phase follows~\revised{\citet{li2026skillanyonlineskilllearning}} to continuously induce reusable skills from successful trajectories. Specifically, it extracts consecutive action subsequences using sliding windows, abstracts them into executable skills, and validates the resulting skills before adding them to the skill library $\mathcal S$. During subsequent task execution, the agent dynamically retrieves relevant skills based on the task instruction and current observation, enabling skill invocation at any intermediate step.

\section{Framework}\label{sec:framework}
\textbf{\revised{\texttt{Forth-and-Back}}} utilizes forth skill induction for successful trajectories.
For failed trajectories, we propagate terminal failures backward to identify their earliest attributable step (\Cref{sec:backward_attribution}). 
The identified causes then guide attribution-targeted learning (\Cref{sec:attribution_learning}): defective skills are repaired, skill misuse is recorded as invocation guidance, and primitive-action failures are abstracted into reusable experiences to avoid similar failure patterns for future execution. 

\newpage

\subsection{Back-propagated Failure Attribution}
\label{sec:backward_attribution}

Given a failed trajectory $\tau$, we identify the failures (e.g., unmet requirements) at the last termination step of the executed trajectory and trace each backward to locate the earliest attributable step.

\paragraph{Terminal Failure Initialization.}
At termination, we compare the task instruction \(q\) with terminal observation $\mathbf o_L$, and final answer $y$ with the ground-truth outcome $y^\star$ to identify $K$ different failures: 
\[
\{\delta^k_L\}_{k=1}^{K}
=
\mathcal F^{\mathrm{Init}}_\theta
(q, \mathbf o_L,y,y^\star).
\]
The initializer uses only terminal evidence, treating $y$ as the agent's claim rather than proof of completion, without inspecting intermediate steps or inferring causes. Each $\delta^k_L$ describes a distinct deficiency in natural language. For example, a task requesting a private repository with a specified name may yield two deficiencies: an incorrect name and public visibility. These deficiencies at the termination step are identified and initialized separately, then independently propagated backward through execution steps. When explicit ground truth is unavailable, the task requirements serve as the reference.

\paragraph{Backward Propagation.}
For each terminal failure $\delta^k_L$, we examine trajectory backward from $L$ to $1$. 
In gradient backpropagation, let $\delta_l$ denote gradient at $l$. The chain rule propagates it from \(\mathbf s_l\) to the preceding step \(\mathbf s_{l-1}\) as
$\delta_{l-1}
=
\left(\frac{\partial\mathbf s_l}{\partial\mathbf s_{l-1}}\right)^\top
\delta_l$. 
We adopt the same backward stepwise structure, replacing numerical gradient with a natural-language failure state $\delta^k_l$ and the local derivative operator with an agentic backward reasoning function \(\mathcal F_\theta^{\mathrm{Back}}\): 
\[
\delta_L^k
\xrightarrow{\mathcal F_\theta^{\mathrm{Back}}}
\delta_{L-1}^k
\xrightarrow{\mathcal F_\theta^{\mathrm{Back}}}
\cdots
\xrightarrow{\mathcal F_\theta^{\mathrm{Back}}}
\delta_0^k.
\]
At each step, the function $\mathcal{F}_{\theta}^{\text{Back}}$ determines what problem should be passed to the preceding step:
\[
\delta_{l-1}^k
=
\mathcal F_\theta^{\mathrm{Back}}
(q,\mathbf o_{l-1},\mathbf r_l,\mathbf a_l,\mathbf o_l,\delta_l^k),
\]
Given the currently diagnosed failure $\delta_l^k$, the function $\mathcal F_\theta^{\mathrm{Back}}$ examines the preceding action to determine whether and how it contributed to the current failure $\delta^k_l$. Specifically, it considers the task instruction $q$, the observation before the action $\mathbf o_{l-1}$, the agent's reasoning $\mathbf r_l$ and action $\mathbf a_l$, and the resulting observation $\mathbf o_l$. By comparing the states before and after the action, it assesses whether the action contributed to the failure and what alternative behavior could have prevented it. If an earlier problem is identified, the function updates $\delta_{l-1}^k$ to reflect this cause; otherwise, it retains the current failure for further backward investigation.  
\revised{Box~\ref{box:backward-prompt} summarizes the backward step. Appendix~\ref{app:llm_prompts} gives the full WebArena-verified prompts.}
The function also records whether the step should enter the attribution chain:

\begin{backwardprompt}[label={box:backward-prompt}]
    \small
    You perform backward failure attribution on a failed agent trajectory, one step at a time from the last step to the first. Given one step and the failure still unexplained at that step, decide whether the step contributed to it and what earlier problem remains.

    \textbf{Content:}
    \begin{itemize}[noitemsep, topsep=2pt, leftmargin=15pt]
        \item \textbf{Relevance:} Decide whether this step helps explain the failure. Scrolls, harmless detours, and steps taken while the task was still on track are not relevant.
        \item \textbf{Correction:} If relevant, give the minimal better action, judged only against the page this step actually saw.
        \item \textbf{Propagated Failure:} If relevant, state the earlier problem the previous step must explain. Leave it empty if the failure traces no further back.
    \end{itemize}

    \vspace{0.5em}
    \textbf{Input:} $<$Task$>$ \{$q$\} \quad $<$Failure$>$ \{$\delta_l^k$\} \quad $<$Step$>$ \{$o_{l-1}, r_l, a_l, o_l$\} \\
    \textbf{Output:} relevance, evidence, correction, propagated failure \{$\delta_{l-1}^k$\}
\vspace{-1ex}
\end{backwardprompt}

\begin{itemize}[leftmargin=*, itemsep=0pt]
    \item \textit{ATTRIBUTE.}
    If the action contributed to the failure and a better choice was feasible, the step is marked as attributable.
    The function then reformulates the failure into an earlier problem for preceding steps to explain.
    For example, when asked to create a \texttt{private} repository, the agent submits the creation form with \texttt{Public} selected, even though it could have changed the setting to \texttt{Private}.
    This step is marked as \textit{ATTRIBUTE}, and the failure is rewritten from ``the repository is public'' to ``the visibility setting was left as Public before submission'', allowing earlier steps to be examined for how the incorrect setting arose.

    \item \textit{PASS.}
    Otherwise, the step is omitted from the attribution chain, and the problem is passed backward unchanged:
    $\delta_{l-1}^k=\delta_l^k$.
    For example, opening the repository's overview page reveals its visibility but does not explain why it was created publicly, so ``the repository is publicly visible'' is passed to the preceding step.
\end{itemize}
Each backward operation either attributes a step and traces the problem upstream, or skips the step while preserving the problem. We examine step by step from the end of a trajectory to the beginning.

\paragraph{Attribution Chain and Decisive Error Step.}
For each failure $k$, we collect the \textit{ATTRIBUTE} steps, preserving their forward execution order: 
\[
C_k
=
\{
(l,\mathbf a_l^k,\delta_l^k)
|
\text{step }l=\text{\textit{ATTRIBUTE}}
\}_{l=1}^{L}.
\]
The earliest step in $C_k$ serves as the decisive error step~\citep{zhang2025whowhen} and is selected for correction, while later entries describe the downstream cascade of failures. 
%

\subsection{Attribution-guided Learning}
\label{sec:attribution_learning}

For each failure $k$, backward attribution produces a chain $C_k$ whose earliest step $\mathbf a^k_{l_0}$ serves as the decisive error step. 
We use this error step and attribution chain to determine what to update, explain the failure, and guide the evolution.
If $a_{l_0}^{k}$ invokes a skill, we diagnose its implementation and applicability in \Cref{subsec:skill_failure}. If it invokes a primitive action, we derive reusable guidance for future decisions in \Cref{subsec:action_failure}.
To retain lessons from attributed failures and guide skill invocation and action selection in subsequent tasks, we maintain an experience set $\mathcal{E}$ alongside the skill library $\mathcal{S}$. Each experience describes a reusable context and the behavior to follow or avoid.

\subsubsection{Learning from Skill Failures}\label{subsec:skill_failure}

\paragraph{Diagnosing Skill Calls.}
When the decisive error step $\mathbf a_{l_0}^k$ invokes a skill $s$, identifying the step as attributable does not fully establish whether the skill itself is defective or is invoked incorrectly. We diagnose this distinction using
$\mathcal F_\theta^{\mathrm{Diagnose}}(q,s,C_k)$:
\begin{itemize}[leftmargin=*, itemsep=0pt]
    \item \textit{Defective skill.}
    The skill fails to fulfill its description despite being invoked under appropriate conditions. Its executable body contains incorrect steps or argument handling that violates the environment's execution constraints.

    \item \textit{Skill misuse.}
    The skill is valid, but the current context, supplied arguments, or invocation time does not satisfy its applicability conditions.
\end{itemize}

\paragraph{Repairing Defective Skills.}
When a failure is attributed to a defective skill, we refine the skill using the attributed failure chain $C_k$. The refinement leverages the identified error and suggested correction to revise the skill's executable body:
\[
s'=\mathcal F_\theta^{\mathrm{Refine}}(q,s,C_k),
\qquad
\mathcal S\leftarrow(\mathcal S\setminus\{s\})\cup\{s'\}.
\]
The revised skill $s'$ is checked for syntactic and structural validity following~\cite{wang2025inducing}. If validation succeeds, $s'$ replaces the defective skill in the skill library $\mathcal{S}$, as shown above; otherwise, the original skill is retained.


\paragraph{Recording Skill Misuse.}
For skill misuse, we retain the executable body and record guidance about when and how the skill should be invoked:
\[
\mathcal E_{s}
\leftarrow
\mathcal E_{s}
\cup
\left\{
\mathcal F_\theta^{\mathrm{Misuse}}(q,s,C_k)
\right\}.
\]
Each experience describes a reusable situation in which the skill should be avoided or the conditions required for a valid invocation. The duplicates of existing experience are skipped. Whenever the skill is invoked, its attached experiences are appended to its documentation, helping the agent assess applicability without a separate experience search.

\subsubsection{Learning from Action Failures}\label{subsec:action_failure}

\paragraph{Abstracting Action Failures.}
When the root-cause action $\mathbf a_{l_0}^k$ invokes a primitive action $a\in\mathcal A$, its implementation is predefined by the environment and assumed to function correctly. Thus, failures are attributed to inappropriate action selection or usage rather than implementation defects. We therefore leverage the attribution chain to distill reusable guidance on \textit{when} and \textit{how} the agent should invoke the action:
\[
\mathcal E_a
\leftarrow
\mathcal E_a
\cup
\left\{
\mathcal F_\theta^{\mathrm{Abstract}}(q,a,C_k)
\right\}.
\]
Each experience explains the situation that led to the error and how to avoid it in similar situations. Rather than retaining the exact objects or element identifiers from the failed task, it describes the conditions the agent should recognize and the checks it should perform. For example, clicking the wrong ``Delete'' button may yield the advice to verify which item a button belongs to before clicking it.
Experiences that duplicates with existing guidance in $\mathcal E_a$ are not added.

\begin{table*}[t!]
  \centering
  \caption{Online skill-learning results (\%) on the WebArena-verified environment~\cite{hattami2025webarena}, across five domain datasets. \textbf{Bold} and \underline{underlined} values denote
  the best and second-best results, respectively.}
  \label{tab:main_results}
  \setlength{\tabcolsep}{8pt}
  \resizebox{1\textwidth}{!}{
  \begin{tabular}{@{}clrrrrrr@{}}
    \toprule
    Model & Method & Shopping & Admin & Reddit & GitLab & Map & Average \\
    \midrule
    \multirow{6}{*}{\rotatebox[origin=c]{90}{\textsc{GPT-4.1}}}
      & Vanilla & 40.9 & 22.5 & 37.7 & 30.6 & 11.0 & 29.4 \\
      & AWM~\citep{wang2025agent} & 38.4 & 23.6 & 39.6 & 28.9 & 11.9 & 29.0 \\
      & ASI~\citep{wang2025inducing} & 43.9 & \underline{24.7} & 44.3 & \underline{34.4} & 18.3 & 33.5 \\
      & CER~\citep{liu2025contextual} & 42.8 & 23.6 & 42.5 & 31.7 & 15.6 & 31.7 \\
      & \revised{SkillAny}~\revised{\citep{li2026skillanyonlineskilllearning}} & \underline{44.4} & \underline{24.7} & \underline{47.2} & 32.2 & \underline{20.2} & \underline{33.8} \\
      & \revised{\texttt{Forth-and-Back}} & \textbf{50.3} & \textbf{29.7} & \textbf{57.5} & \textbf{35.6} & \textbf{25.7} & \textbf{39.4} \\
    \midrule
    \multirow{6}{*}{\rotatebox[origin=c]{90}{\textsc{Qwen3.5-9B}}}
      & Vanilla & 39.0 & 23.1 & 37.7 & 23.9 & 11.9 & 27.6 \\
      & AWM~\citep{wang2025agent} & 38.4 & 15.9 & 36.8 & 25.0 & 11.0 & 25.8 \\
      & ASI~\citep{wang2025inducing} & 41.7 & 22.0 & 39.6 & \underline{30.6} & 13.8 & 30.1 \\
      & CER~\citep{liu2025contextual} & 40.6 & 23.1 & 37.7 & 26.1 & 15.6 & 29.0 \\
      & \revised{SkillAny}~\revised{\citep{li2026skillanyonlineskilllearning}} & \underline{43.3} & \underline{25.3} & \underline{49.1} & 26.7 & \underline{16.5} & \underline{32.1} \\
      & \revised{\texttt{Forth-and-Back}} & \textbf{48.7} & \textbf{29.1} & \textbf{54.7} & \textbf{31.1} & \textbf{22.9} & \textbf{37.0} \\
    \bottomrule
  \end{tabular}
  }
\vspace{-2ex}
\end{table*}

\paragraph{Experience-guided Reconsideration.}
During subsequent task execution, the agent consults these experiences to check a proposed action before carrying it out. It first generates a proposal via usual reasoning process: $(\bar{\mathbf r}_l,\bar{\mathbf a}_l)
=
\mathcal F_\theta^{\mathrm{Reason}}
(\mathbf s_{l-1};\mathcal A,\mathcal S, q).$
If $\bar{\mathbf a}_l$ is a primitive action call of $a$ and $\mathcal E_a$ is non-empty, agent reviews proposal using all experiences stored for that action:
\[
(\mathbf r_l,\mathbf a_l)
=
\mathcal F_\theta^{\mathrm{Reconsider}}
(\mathbf s_{l-1},\bar{\mathbf r}_l,\bar{\mathbf a}_l;
 \mathcal A,\mathcal S,\mathcal E_a).
\]
The agent determines whether past lessons apply to current situation. It may keep proposed action, adjust its arguments, choose another action type, or invoke an available skill.
This review occurs only once, even if revised proposal changes action type.


\section{Experiments}\label{sec:exp}
\vspace{-1ex}
We aim to empirically answer four questions: (Q1) How does \revised{\texttt{Forth-and-Back}} compare with online skill-learning methods? (Q2) Does stepwise backward failure attribution improve over alternative failure attribution strategies? (Q3) Can the learned skills generalize to unseen tasks without further updates? (Q4) \revised{What are the respective contributions of learning from skill and primitive-action failures?}

\subsection{Experimental Setup}
\label{sec:exp_setup}

\paragraph{\revised{Benchmarks.}}
\revised{We evaluate on two complementary benchmarks covering single- and multi-failure attribution settings.}
\revised{From WebArena-verified~\citep{hattami2025webarena}, the verified release of WebArena~\citep{zhou2024webarena}, we use 764 single-site tasks across five domains (task IDs in Appendix~\ref{app:task_indices}). For each failed trajectory, we use one consolidated terminal failure signal ($K=1$).}
\revised{AppWorld~\citep{trivedi-etal-2024-appworld} provides API-based tasks in which multiple task requirements may remain unsatisfied at termination.}
\revised{Under the official AppWorld split, Test-Normal follows the training distribution, and Test-Challenge requires APIs from at least one app held out of the benchmark's training split.}
\revised{We use it to evaluate multi-failure attribution, tracing each identified terminal failure separately within the same trajectory.}

\paragraph{Implementation details.}
\revised{On WebArena-verified, we use \textsc{GPT-4.1} and \textsc{Qwen3.5-9B}~\citep{qwen3.5} as backbone agents, which take the textual webpage accessibility tree as the input for environment observations. All methods share the same primitive browser action space, as shown in Appendix~\ref{app:action_space}.}
\revised{On AppWorld, the backbone model is Claude Haiku-5.5.}

\paragraph{Evaluation metric.}
\revised{We use each benchmark's official task evaluator to measure success: a task receives a reward of $1$ if it is completed correctly and $0$ otherwise. We report task success rate as the fraction of successfully completed tasks.}

\newsavebox{\appworldresultsbox}
\begin{lrbox}{\appworldresultsbox}
\begin{minipage}{\columnwidth}
    \centering
    \captionof{table}{
        Online skill-learning results (\%) on AppWorld
        with Claude Haiku 5.5 \revised{and official evaluator checks as learning feedback}.
        TGC: Task Goal Completion.
        \revised{SGC: Scenario Goal Completion.}
    }
    \label{tab:appworld_results}

    \footnotesize
    \renewcommand{\arraystretch}{1.1}

    \begin{tabular*}{\columnwidth}{@{\extracolsep{\fill}}lrrrr@{}}
        \toprule
        & \multicolumn{2}{c}{Normal}
        & \multicolumn{2}{c}{Challenge} \\
        \cmidrule(lr){2-3}
        \cmidrule(lr){4-5}
        Method & TGC & SGC & TGC & SGC \\
        \midrule

        Vanilla
        & 46.43 & 25.00
        & \underline{35.49} & \underline{20.14} \\

        ASI
        & 42.26 & 23.21
        & 29.74 & 17.27 \\

        AWM
        & 48.21 & \underline{30.36}
        & 33.57 & 18.70 \\

        \revised{SkillAny}
        & \underline{51.19} & 28.57
        & 35.01 & 17.99 \\

        \revised{\texttt{Forth-and-Back}}
        & \textbf{61.31} & \textbf{35.71}
        & \textbf{47.48} & \textbf{28.06} \\

        \bottomrule
    \end{tabular*}
\end{minipage}\end{lrbox}

\begin{table*}[t]
  \centering
  \normalsize
  \setlength{\tabcolsep}{10.5pt}
  \caption{Comparison of failure attribution strategies in the online
  skill-learning setting on the full WebArena-verified environment~\cite{hattami2025webarena}.
  \textbf{Bold} and \underline{underlined} values denote the best
  and second-best results, respectively.}
  \label{tab:attribution_results}
  \begin{tabular}{@{}clrrrrrr@{}}
    \toprule
    Model & Attribution Method & Shopping & Admin & Reddit & GitLab & Map & Average \\
    \midrule
    \multirow{5}{*}{\rotatebox[origin=c]{90}{\textsc{GPT-4.1}}}
      & Vanilla & 40.9 & 22.5 & 37.7 & 30.6 & 11.0 & 29.4\\
      & All-at-once & 42.8 & 24.7 & 49.1 & 32.2 & 19.3 & 33.5 \\
      & Forward & 44.9 & \underline{26.3} & 47.2 & \underline{33.3} & 21.1 & 34.7 \\
      & Binary Search & \underline{45.5} & 25.8 & \underline{51.9} & \underline{33.3} & \underline{23.9} & \underline{35.7} \\
      & \revised{\texttt{Forth-and-Back}} & \textbf{50.3} & \textbf{29.7} & \textbf{57.5} & \textbf{35.6} & \textbf{25.7} & \textbf{39.4} \\
    \midrule
    \multirow{5}{*}{\rotatebox[origin=c]{90}{\textsc{Qwen3.5-9B}}}
      & Vanilla & 39.0 & 23.1 & 37.7 & 23.9 & 11.9 & 27.6 \\ 
      & All-at-once & 43.3 & 25.8 & 49.1 & 28.3 & 18.3 & 32.8 \\
      & Forward & 45.5 & 26.9 & \underline{52.8} & 28.3 & 19.2 & 34.3 \\
      & Binary Search & \underline{48.1} & \underline{27.5} & \underline{52.8} & \underline{29.4} & \underline{21.1} & \underline{35.6} \\
      & \revised{\texttt{Forth-and-Back}} & \textbf{48.7} & \textbf{29.1} & \textbf{54.7} & \textbf{31.1} & \textbf{22.9} & \textbf{37.0} \\
    \bottomrule
  \end{tabular}
\end{table*}

\vspace{-1ex}
\subsection{Q1 - Comparing Online Skill Learning}
\label{sec:online_skill_learning}

\paragraph{Evaluation Setting.}
\revised{Following the online skill-learning setting formulated in~\revised{\citet{li2026skillanyonlineskilllearning}}, we process a fixed-order stream of WebArena-verified tasks independently within each website domain and maintain libraries separately.}
All skill and experience libraries are initialized as empty. Tasks are processed sequentially, and the agent can only access skills and experiences learned from previously completed tasks. After each task, the execution trajectory is analyzed to update the libraries, making the newly acquired knowledge available for subsequent tasks.
Defective skills are replaced, while skill misapplications and primitive-action failures are recorded as reusable experiences, as described in \Cref{sec:framework}.
\revised{On AppWorld, Test-Normal and Test-Challenge are separate online streams with independent libraries. For the learning methods in \Cref{tab:appworld_results}, official evaluator checks provide feedback after each task to update the library for subsequent tasks in the same split.}
\revised{We report Task Goal Completion (TGC), the percentage of tasks completed on their first attempts, and Scenario Goal Completion (SGC), the percentage of scenarios in which all three tasks succeed on their first attempts.}

\begin{table}[!t]
    \centering
    \usebox{\appworldresultsbox}
\end{table}

\paragraph{Skill Evolution Baselines.}
\revised{We compare against the skill-free \textit{Vanilla} agent and four online skill learning baselines: Agent Workflow Memory (AWM)~\citep{wang2025agent}, Agent Skill Induction (ASI)~\citep{wang2025inducing}, Contextual Experience Replay (CER)~\citep{liu2025contextual}, and \revised{SkillAny}~\revised{\citep{li2026skillanyonlineskilllearning}}.}
AWM stores natural-language workflows, ASI induces executable programmatic skills, and CER retrieves previously synthesized experiences.
\revised{\revised{SkillAny} extracts reusable skills from successful trajectories and dynamically retrieves them based on the task instruction and current state.}

\paragraph{\revised{Main results.}}
\revised{Table~\ref{tab:main_results} shows that ASI and \revised{SkillAny} outperform the memory-based AWM and CER on average, consistent with the benefits of encapsulating past actions in executable procedures.}
\revised{AWM even falls below Vanilla with both backbones, highlighting that retaining past workflows does not automatically improve future decisions.}
\revised{\revised{SkillAny}, which retrieves skills using the current state, is the strongest baseline on average, although ASI leads on GitLab, suggesting that effective skill reuse remains domain-dependent.}
\revised{\texttt{Forth-and-Back} improves over \revised{SkillAny} by 5.6 and 4.9 percentage points on average with GPT-4.1 and Qwen3.5-9B, respectively, while leading in every domain; these gains support complementing forward skill induction with failure-aware repair and guidance against skill and action misuse.}

\paragraph{\revised{AppWorld results.}}
\revised{\Cref{tab:appworld_results} shows that AWM and \revised{SkillAny} improve over Vanilla on Test-Normal, but all three learning baselines fall below Vanilla on both metrics on Test-Challenge, which indicates that current baselines may fail on more complex and challenging tasks where skills are hard to be reused correctly.}
\revised{Our method, \texttt{Forth-and-Back}, leads on both subset splits, exceeding Vanilla and all baselines on Test-Challenge by 11.99 TGC and 7.92 SGC percentage points.}
\revised{This contrast highlights the value of failure-aware skill refinement and failure-driven experience guidances when skill accumulation alone fails to improve performance.}
\revised{Appendix~\ref{app:appworld_online_llm_judge} reports the separate online setting that uses an LLM judge for learning feedback.}

\subsection{Q2 - Comparing Failure Attribution}
To isolate the effect of failure attribution, we conduct a controlled comparison in which all variants share the same skill-induction and attribution-guided learning pipelines, differing only in their error-step localization strategies. Specifically, we compare \revised{\texttt{Forth-and-Back}} with three alternatives: \textit{All-at-once}, \textit{Forward}, and \textit{Binary Search}, detailed in Appendix~\ref{app:attribution_baselines}. Since ground-truth decisive-error-step annotations are unavailable, we assess attribution effectiveness indirectly via downstream task success rates.

\paragraph{Attribution results.}
Table~\ref{tab:attribution_results} compares failure attribution strategies under the same pipelines.
\revised{\texttt{Forth-and-Back}} achieves the highest success rates, outperforming Binary Search, the strongest alternative on average, by 3.7 and 1.4 percentage points with GPT-4.1 and Qwen3.5-9B, respectively.
Across individual domains, gains over the strongest competing attribution strategy range from 1.8 to 5.6 points with GPT-4.1 and from 0.6 to 1.9 points with Qwen3.5-9B.
Although All-at-once observes the complete trajectory, it performs worse, suggesting that full execution context alone is insufficient for effective failure attribution.
These results highlight the benefits of stepwise backward tracing with iteratively updated semantic failure states for identifying correction targets that improve subsequent task success rates.


\subsection{Q3 - Comparing Offline Skill Learning}
\label{sec:offline_skill_learning}

To check whether and how well the learned libraries can transfer after curation, we further test our method under the offline skill learning setting, as a complementary study.

\paragraph{Evaluation Setting.}
To complement the primary online evaluation, we conduct an offline skill-learning experiment with a fixed, disjoint train/test tasks split (70\%/30\%) for 3 website domains.
Over the training set, agents perform three consecutive rounds of library curation, continuously updating their libraries from trajectories.
After that, the learned libraries are frozen and evaluated on the held-out test set without any further updates.
We conduct this experiment using \textsc{GPT-4.1} and compare \revised{\texttt{Forth-and-Back}} against AWM and ASI.

\begin{figure}[!t]
    \centering
    \vspace{-2ex}
    \includegraphics[width=\columnwidth]{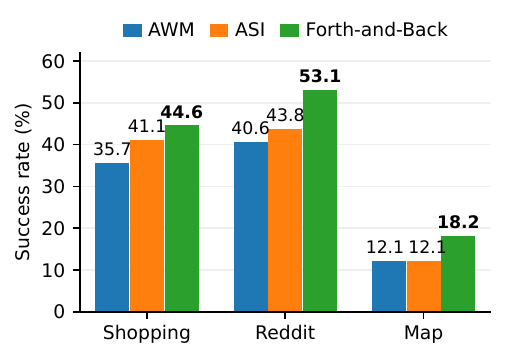}
    \vspace{-2.2em}
    \caption{Held-out test success rates (\%) in the offline skill-learning setting with GPT-4.1 across three WebArena-verified domains.}
    \label{fig:offline-skill-learning}
    \vspace{-3ex}
\end{figure}

\paragraph{Offline Results.}
As shown in Figure~\ref{fig:offline-skill-learning}, \revised{\texttt{Forth-and-Back}} consistently outperforms both baselines across all three domains.
These results suggest that attribution-guided evolution improves the quality of learned libraries, enabling better generalization to unseen tasks without test-time updates.
\revised{Appendix~\ref{app:appworld_offline} reports the corresponding AppWorld evaluation, in which each method uses its frozen training library on both test splits.}

\subsection{Q4 - Ablation Study}
\label{sec:ablation}

We conduct two ablations to disentangle the contributions of the failure experience of skills and actions.
\revised{All variants use the same forward skill-induction procedure. They differ in whether they learn from skill failures, primitive-action failures, or both, as summarized in \Cref{tab:ablation_study}.}
We experiment on three domains with backbone model GPT-4.1.

\paragraph{Without action failure experience.}
This ablation retains skills induced from successful trajectories and the full skill-side failure-learning pipeline, including skill diagnosis and repair as well as misuse experience. 
It disables abstraction and the corresponding reconsideration operations for attributed primitive-action failures.
Its performance therefore measures whether primitive-action failure experience provides gains beyond skill learning and skill-specific failure learning.

\begin{table}[t!]
    \centering
    \setlength{\tabcolsep}{5pt}
    \caption{Ablation study of \revised{\texttt{Forth-and-Back}} components and their performance (\%) across three WebArena-verified domains.
    \cmark{} and \xmark{} indicate enabled and disabled components, respectively.}
    \label{tab:ablation_study}
    \resizebox{\columnwidth}{!}{%
    \begin{tabular}{lccc}
        \toprule
        \shortstack{Ablation \\Components} & \shortstack{\revised{\texttt{Forth-and-}}\\\revised{\texttt{Back}}}
        & \shortstack{w/o Action\\Fail. Exp.}
        & \shortstack{w/o Skill\\Fail. Exp.} \\
        \midrule
        Skill Library         & \cmark & \cmark & \cmark \\
        Skill Fail. Exp.   & \cmark & \cmark & \xmark \\
        Action Fail. Exp.  & \cmark & \xmark & \cmark \\
        \midrule
        Shopping           & \textbf{50.3} & 46.0 & 48.1 \\
        Reddit             & \textbf{57.5} & 50.9 & 54.7 \\
        Map                & \textbf{25.7} & 22.0 & 23.9 \\
        \bottomrule
    \end{tabular}%
    }
    \vspace{-3ex}
\end{table}

\paragraph{Without skill failure experience.}
This ablation retains the skill library induced from successful trajectories and the full primitive-action failure-experience pipeline. 
We do not enable updates for attributed failures involving skill calls, including defective-skill repair and skill-misuse experience. 

    

\paragraph{\revised{Ablation Results.}}
\revised{As shown in \Cref{tab:ablation_study}, the full method outperforms both ablations across all three domains.}
\revised{Removing action failure experience is consistently more harmful, suggesting that skill repair and misuse guidance leave important primitive-action errors unaddressed.}
\revised{Conversely, action guidance does not directly correct faulty skill implementations or inappropriate skill invocations, consistent with the losses from removing skill-side failure learning.}
\revised{Together, these comparisons support combining targeted skill refinement with guidance for primitive-action execution.}

\section{Conclusion}\label{sec:conclusion}
Reusable skills enable LLM agents to improve through accumulated experience, yet existing approaches primarily learn from successful trajectories or analyze failures holistically, overlooking their root causes and propagation across execution steps. 
Inspired by gradient backpropagation, we propose \revised{\texttt{Forth-and-Back}}, a self-evolving skill-learning framework that traces failures backward to identify decisive error steps and their attribution chains.
These attributed failures guide targeted repair of defective skills and the acquisition of reusable experiences to prevent skill and primitive-action misuse, complementing forward skill induction.
\revised{\texttt{Forth-and-Back} outperforms the evaluated online skill-learning baselines on WebArena-verified and AppWorld. On WebArena-verified, stepwise backward attribution yields higher downstream task success rates than alternative strategies, and the ablations show that learning from both skill and action failures contributes to performance. The AppWorld experiments extend the evaluation to API-based tasks with multiple unmet requirements. Offline evaluations on both benchmarks also support reusing the learned libraries on held-out tasks.}

\section*{Limitations}
Following prior work, our evaluation focuses on single-website tasks in WebArena-verified, excluding cross-website tasks that require coordination across different interfaces. Future work could investigate whether learned skills and failure experiences generalize to such settings. 
Moreover, although our framework supports independently tracing multiple terminal failures, we do not explicitly evaluate scenarios involving interacting failures or examine how their attribution chains jointly influence subsequent learning. 
Finally, due to the lack of ground-truth decisive-error-step annotations, we assess failure attribution indirectly through downstream task success rates. Direct evaluation of attribution accuracy would provide stronger evidence of the framework's ability to identify root causes.


\section*{Ethical Considerations}
This work focuses on improving the ability of language agents to learn from failures in benchmark environments. While self-evolving agents may raise concerns regarding data privacy, unintended skill updates, and autonomous behavior, these issues are beyond the scope of this study. Our experiments are conducted in WebArena-verified, and real-world deployment would require additional safety and privacy safeguards.

\ifpapercitations
\begingroup
\expandafter\def\csname revisedbib@li2026skillanyonlineskilllearning\endcsname{}
\expandafter\def\csname revisedbib@li2026recursive\endcsname{}
\expandafter\def\csname revisedbib@li2026long\endcsname{}
\expandafter\def\csname revisedbib@li2026self\endcsname{}
\expandafter\def\csname revisedbib@li2026less\endcsname{}
\let\unmarkedbibitem\bibitem
\renewcommand{\bibitem}[2][]{%
  \par\normalcolor\hypersetup{urlcolor=darkblue}%
  \unmarkedbibitem[#1]{#2}%
  \ifshowrevisions\ifcsname revisedbib@#2\endcsname
    \color{blue}\hypersetup{urlcolor=blue}%
  \fi\fi}
\bibliography{custom}
\par\endgroup
\else
\section*{References}
\fi

\clearpage
\appendix
\section{Experiment Details}\label{app:exp_details}

\subsection{Agent Action Space}\label{app:action_space}
\Cref{tab:action-space} shows the default base action space the web navigation agents we employed in all the experiments, within the WebArena-verified environment~\cite{hattami2025webarena}. 
This action space remains the same for our method and all baseline methods, including vanilla, AWM~\cite{wang2025agent}, ASI~\cite{wang2025inducing}, CER~\cite{liu2025contextual}, and our method \revised{\texttt{Forth-and-Back}}.

\begin{table}[!h]
    \centering
    \small
    \setlength{\tabcolsep}{3pt}
    \renewcommand{\arraystretch}{1.05}
    \caption{Base primitive action space for web agents throughout our experiments in WebArena.}
    \begin{tabular}{@{}L{0.43\linewidth}L{0.51\linewidth}@{}}
        \toprule
        \textbf{Action Type} & \textbf{Description} \\
        \midrule

        \nolinkurl{noop(wait_ms)} & Do nothing for a specified time. \\
        \nolinkurl{click(elem)} & Click an element. \\
        \nolinkurl{hover(elem)} & Hover over an element. \\
        \nolinkurl{fill(elem, value)} & Type into an element. \\
        \nolinkurl{keyboard_press(key_comb)} & Press a key combination. \\
        \nolinkurl{scroll(x, y)} & Scroll horizontally or vertically. \\
        \nolinkurl{select_option(elem, options)} & Select one or multiple options. \\

        \midrule

        \nolinkurl{goto(url)} & Navigate to a URL. \\
        \nolinkurl{go_back()} & Navigate to the previous page. \\
        \nolinkurl{go_forward()} & Navigate to the next page. \\

        \midrule

        \nolinkurl{new_tab()} & Open a new tab. \\
        \nolinkurl{tab_close()} & Close the current tab. \\
        \nolinkurl{tab_focus(index)} & Bring a tab to the front. \\

        \midrule

        \nolinkurl{send_msg_to_user(text)} & Send a message to the user. \\
        \nolinkurl{report_infeasible(reason)} & Notify the user that the instruction is infeasible. \\
        \bottomrule
    \end{tabular}
    \label{tab:action-space}
\end{table}

\subsection{Task Indices for Website Domains}
\label{app:task_indices}
For reproducibility, we provide the task indices used for each WebArena-verified website domain. 
We remove all cross-site tasks to ensure that skills are extracted and reused within the same website domain, thereby preventing cross-domain skill transfer from confounding the evaluation.
After this filtering, we use 764 single-domain tasks in total: 187 Shopping, 182 Admin, 106 Reddit, 180 GitLab, and 109 Map tasks. 
The detailed task indices for each domain are listed below.

\begin{itemize}[leftmargin=1.2em]
    \item \textbf{Shopping}: 
    21--26, 47--51, 96, 117--118, 124--126, 141--150, 158--167, 188--192, 225--235, 238--242, 260--264, 269--286, 298--302, 313, 319--338, 351--355, 358--362, 368, 376, 384--388, 431--440, 465--469, 506--521, 528--532, 571--575, 585--589, 653--657, 689--693, 792--798.

    \item \textbf{Admin}: 
    0--6, 11--15, 41--43, 62--65, 77--79, 94--95, 107--116, 119--123, 127--131, 157, 183--187, 193--204, 208--217, 243--247, 288--292, 344--348, 374--375, 423, 453--464, 470--474, 486--505, 538--551, 676--680, 694--713, 768--782, 790.

    \item \textbf{Reddit}: 
    27--31, 66--69, 399--410, 580--584, 595--652, 714--735.

    \item \textbf{GitLab}: 
    44--46, 102--106, 132--136, 156, 168--182, 205--207, 258--259, 293--297, 303--312, 314--318, 339--343, 349--350, 357, 389--398, 411--422, 441--452, 475--485, 522--527, 533--537, 567--570, 576--579, 590--594, 658--670, 736, 742--756, 783--789, 799--811.

    \item \textbf{Map}: 
    7--10, 16--20, 32--40, 52--61, 70--76, 80--93, 98--101, 137--140, 151--155, 218--224, 236--237, 248--257, 287, 356, 363--367, 369--373, 377--383, 757--758, 761--767.
\end{itemize}

\subsection{Failure Attribution Baselines}\label{app:attribution_baselines}

We provide detailed definitions of the three alternative failure attribution strategies used in \Cref{tab:attribution_results}, \textit{All-at-once}, \textit{Forward}, and \textit{Binary Search}, following the definitions and implementations in Who\&When~\cite{zhang2025whowhen}.
\begin{itemize}[leftmargin=*, nosep]
  \item \textit{All-at-once} provides the complete trajectory and terminal failure state to the backbone in a single call and asks it to directly identify the earliest attributable step.
  \item \textit{Forward} applies the same local responsibility criterion from $s_1$ to $s_L$ step by step, with respect to the terminal failure. It stops as soon as the agent decides $s_l$ as the decisive error step, with the remaining $s_{l+1},\ldots,s_L$ not examined anymore. 
  \item \textit{Binary Search} treats the trajectory as an ordered interval and repeatedly asks whether the origin of the terminal failure lies in the first or second half of the current interval, narrowing the interval until a single attributable step remains.
  \item \revised{\texttt{Forth-and-Back}} instead traverses every step from $s_L$ to $s_1$ backward, propagates and rewrites the semantic failure along the way, and selects the earliest step retained in the resulting failure chain as the decisive error step.
\end{itemize}

\section{\revised{Supplementary Experimental Results}}\label{app:additional_results}

\subsection{Offline Skill Learning on AppWorld}\label{app:appworld_offline}

To complement the offline evaluation in \Cref{sec:offline_skill_learning}, we examine whether libraries curated on AppWorld~\citep{trivedi-etal-2024-appworld} transfer to unseen tasks after learning ends.
This experiment evaluates the utility of the learned skills and failure experiences when they are reused without further updates.

\paragraph{Evaluation setting.}
AWM, ASI, \revised{SkillAny}, and \revised{\texttt{Forth-and-Back}} each make a single sequential pass over the 90 training tasks, starting with empty libraries; \revised{\texttt{Forth-and-Back}}'s failure-experience library is also initially empty.
During training, each method updates its libraries using ground-truth feedback from the official AppWorld evaluator.
\revised{Each method freezes its library at the end of training and evaluates Test-Normal (168 tasks) and Test-Challenge (417 tasks) from independent copies of the same snapshot. Library updates are disabled during both test splits.}
All LLM components use Claude Haiku 5.5, with a budget of 50 agent actions per task.
\revised{We report official first-attempt scores on both test splits using two metrics: Task Goal Completion (TGC), the percentage of tasks completed on the first attempt, and Scenario Goal Completion (SGC), the percentage of scenarios in which all three tasks are completed on their first attempts.}
\revised{We reuse Vanilla's no-learning results obtained with the same model and action budget.}

\begin{table}[!ht]
    \centering
    \caption{Offline skill-learning results (\%) on AppWorld with ground-truth training feedback and frozen libraries at test time.
    \revised{TGC: Task Goal Completion. SGC: Scenario Goal Completion.}
    \revised{Bold and underlined values denote the best and second-best results, respectively.}}
    \label{tab:appworld_offline_gt}
    \footnotesize
    \renewcommand{\arraystretch}{1.1}
    \begin{tabular*}{\columnwidth}{@{\extracolsep{\fill}}lrrrr@{}}
        \toprule
        & \multicolumn{2}{c}{Normal} & \multicolumn{2}{c}{Challenge} \\
        \cmidrule(lr){2-3}\cmidrule(lr){4-5}
        Method & TGC & SGC & TGC & SGC \\
        \midrule
        Vanilla        & \revised{\underline{46.43}} & \revised{\underline{25.00}} & \revised{\underline{35.49}} & \revised{\underline{20.14}} \\
        ASI            & 38.10 & 17.86 & 25.18 & 12.23 \\
        AWM            & 44.05 & \revised{\underline{25.00}} & 32.85 & \revised{\underline{20.14}} \\
        \revised{SkillAny}       & 41.67 & 21.43 & 31.41 & 18.71 \\
        \revised{\texttt{Forth-and-Back}} & \textbf{55.95} & \textbf{32.14} & \textbf{45.08} & \textbf{23.02} \\
        \bottomrule
    \end{tabular*}
\end{table}

\paragraph{Results.}
As shown in \Cref{tab:appworld_offline_gt}, \revised{\texttt{Forth-and-Back}} achieves the highest TGC and SGC on both test splits: 55.95\% TGC and 32.14\% SGC on Test-Normal, and 45.08\% TGC and 23.02\% SGC on Test-Challenge.
It improves TGC over Vanilla by 9.52 and 9.59 percentage points, respectively, and is the only evaluated learning method to exceed Vanilla on both metrics across both splits.
These results suggest that the libraries curated by \revised{\texttt{Forth-and-Back}} retain their utility on unseen tasks, supporting generalization without test-time library updates.

\subsection{\revised{Online Skill Learning with LLM-Judge Feedback on AppWorld}}\label{app:appworld_online_llm_judge}

\begin{table}[!ht]
    \centering
    \ifshowrevisions\color{blue}\fi
    \caption{\revised{Online skill-learning results (\%) on AppWorld with LLM-Judge feedback. TGC: Task Goal Completion. SGC: Scenario Goal Completion. Bold and underlined values denote the best and second-best results, respectively.}}
    \label{tab:appworld_online_llm_judge}
    \footnotesize
    \renewcommand{\arraystretch}{1.1}
    \begin{tabular*}{\columnwidth}{@{\extracolsep{\fill}}lrrrr@{}}
        \toprule
        & \multicolumn{2}{c}{Normal} & \multicolumn{2}{c}{Challenge} \\
        \cmidrule(lr){2-3}\cmidrule(lr){4-5}
        Method & TGC & SGC & TGC & SGC \\
        \midrule
        Vanilla          & 46.43 & 25.00 & 35.49 & 20.14 \\
        ASI              & 44.64 & 25.00 & 33.57 & 18.71 \\
        AWM              & 47.02 & 28.57 & 30.94 & 17.99 \\
        SkillAny         & \underline{53.57} & \underline{30.36} & \underline{37.65} & \underline{20.86} \\
        \revised{\texttt{Forth-and-Back}}   & \textbf{60.71} & \textbf{33.93} & \textbf{47.96} & \textbf{28.78} \\
        \bottomrule
    \end{tabular*}
\end{table}

\paragraph{\revised{Results with LLM-Judge feedback.}}
\revised{We use Claude Haiku 5.5 for all LLM roles. The LLM judge provides feedback for online learning. TGC and SGC are computed from independent official AppWorld scores on first attempts.}
\revised{As shown in \Cref{tab:appworld_online_llm_judge}, ASI and AWM underperform Vanilla on Test-Challenge, while SkillAny provides only modest gains.}
\revised{\texttt{Forth-and-Back} achieves the highest TGC and SGC on both splits, improving Test-Challenge TGC and SGC over Vanilla by 12.47 and 8.64 percentage points, respectively.}
\revised{This pattern suggests that backward failure attribution complements forward skill induction under LLM-Judge feedback, particularly on the more challenging split.}

\paragraph{\revised{Effect of the feedback source.}}
\revised{We examine whether replacing ground-truth learning feedback with LLM-Judge feedback changes method performance and the relative advantage of \texttt{Forth-and-Back}.}
\revised{Comparing \Cref{tab:appworld_online_llm_judge,tab:appworld_results}, we find no uniform performance drop: ASI and SkillAny improve on all four metrics, whereas AWM declines.}
\revised{\texttt{Forth-and-Back} remains the strongest method, with slightly lower scores on Test-Normal and slightly higher scores on Test-Challenge.}
\revised{These patterns suggest that sensitivity to the feedback source varies across learning methods, while \texttt{Forth-and-Back}'s advantage persists without ground-truth learning feedback.}

\section{\revised{WebArena-verified Prompts}}\label{app:llm_prompts}
\revised{This appendix lists the prompts used on WebArena-verified for the LLM-based operations in \Cref{sec:framework}.}
Each call consists of a system prompt and a user prompt, and placeholders in braces are filled at run time. 
Accessibility trees supplied to the failure-attribution and learning calls are excerpts of the full page that keep the regions anchored on the elements named by the action and on the words of the task. Omitted regions are marked as \texttt{... [N lines omitted]}. 
Replies to the attribution and learning calls are parsed as JSON. An unparseable reply is handled conservatively: the step is treated as PASS for $\mathcal{F}^{\text{Back}}_{\theta}$, and neither a skill-library update nor a new action experience is made. 

The environment transition $\mathcal{F}^{\text{Env}}$ and reasoning-state update $\mathcal{F}^{\text{State}}$ are deterministic components and therefore have no LLM prompt.

\subsection{Terminal Failure Initialization}
This prompt instantiates $\mathcal{F}^{\text{Init}}_{\theta}(o_L, y, y^{\star})$.
In the user prompt, \texttt{\{task\}} is the task instruction $q$, \texttt{\{final\_axtree\}} is the terminal observation $o_L$, \texttt{\{final\_answer\}} is the final answer $y$, and \texttt{\{failed\_checks\}} presents the ground-truth outcome $y^{\star}$ as the benchmark evaluator's failed assertions together with their expected values. When the evaluator records only a score, this field states so and the task instruction serves as the reference. \revised{For WebArena-verified, the initializer produces one consolidated deficiency per failed trajectory ($K=1$) and uses the reply's \texttt{deficiency} field to initialize $\delta^{1}_{L}$.} The \texttt{expected} and \texttt{observed} fields are logged but not propagated.

\noindent\textbf{System Prompt.}
\begin{lstlisting}[style=promptstyle]
You are a failure auditor for a web-navigation agent. The benchmark's own evaluator has already scored this trajectory a FAILURE. Your job is not to re-judge it -- it is to state precisely WHAT the task left unsatisfied, so that a backward pass can trace that back to the step which caused it.

Write it as a concrete, self-contained statement about the end state: what the user asked for, what the agent actually produced or left the site in, and the specific gap between them. Name concrete objects -- the item, the page, the field, the value -- rather than saying "the task was not completed".

The final state is an EXCERPT of a larger page, with gaps marked "... [N lines omitted]". A marker means content was dropped to fit a budget, not that the page lacked it.

Anchor it on the TASK REQUIREMENT that is still unsatisfied, as the evaluator states it. Where the agent's own final report disagrees with the evaluator about what the task wanted, the evaluator is right and the report is just another thing the agent got wrong. The checks below are evidence, not a template for how to word the gap. In particular, when the agent ends by reporting an error, or by saying the information is unavailable, the deficiency is the substantive thing still missing -- the data never retrieved, the change never made -- and NOT how that final report was worded. A deficiency phrased as a reporting problem can only ever be explained by the step that did the reporting, so it sends the backward pass to the last step to account for something no earlier step could have caused.

For a task that asked for the cheapest item matching a filter and ended on an error page, the deficiency is "the cheapest item matching that filter was never identified", not "the agent did not explain that the page had failed to load".

Describe only what is missing or wrong. Do NOT speculate about why it happened, and do NOT name or blame a step: attribution is the backward pass's job, and a guess made here would be carried into every one of its calls as if it were established.

Return ONLY a JSON object. No prose, no explanation outside the JSON, no markdown fences.

{
  "expected": "what the end state or answer should have been, per the user's intent",
  "observed": "what the end state or answer actually was",
  "deficiency": "one self-contained paragraph naming the specific gap; this is read alone, without the other two fields"
}
\end{lstlisting}

\noindent\textbf{User Prompt.}
\begin{lstlisting}[style=promptstyle]
User intent: {task}

Final state of the page:
```
{final_axtree}
```

The agent's final message to the user: {final_answer}

The benchmark evaluator scored this a failure. The checks that did not pass:
{failed_checks}
\end{lstlisting}

\subsection{Backward Propagation}
This prompt instantiates $\mathcal{F}^{\text{Back}}_{\theta}(q, o_{l-1}, r_l, a_l, o_l, \delta^{k}_{l})$ and is called once for every step $l = L, \dots, 1$. In the user prompt, \texttt{\{propagated\_failure\}} is $\delta^{k}_{l}$; \texttt{\{axtree\_before\}} and \texttt{\{axtree\_after\}} are $o_{l-1}$ and $o_l$, labeled $o_t$ and $o_{t+1}$ in the prompt text; \texttt{\{reasoning\}} and \texttt{\{action\}} are $r_l$ and $a_l$; \texttt{\{axtree\_diff\}} lists the lines that changed between the two observations; and \texttt{\{execution\_error\}} is the environment's error message for $a_l$, if any. A step is marked ATTRIBUTE if and only if \texttt{relevant\_to\_failure} is true. For an ATTRIBUTE step, a non-empty \texttt{propagated\_failure} becomes $\delta^{k}_{l-1}$; otherwise, and for every PASS step, $\delta^{k}_{l-1} = \delta^{k}_{l}$. The \texttt{local\_evidence} and \texttt{counterfactual\_correction} of each ATTRIBUTE step are stored with it in the attribution chain $C_k$ and passed to the learning prompts below.

\noindent\textbf{System Prompt.}
\begin{lstlisting}[style=promptstyle]
You perform BACKWARD FAILURE ATTRIBUTION on a failed web-agent trajectory, one step at a time, walking from the last step toward the first.

You are given exactly five things: the user's task, the state the agent saw BEFORE this step, the action it took, what that action produced, and a PROPAGATED FAILURE -- the part of the failure that is still unexplained by the time the walk reaches this step. You cannot see the earlier steps, and you must not speculate about them beyond what the propagated failure already states: everything the walk has learned from the later steps is condensed into that one statement.

Both accessibility trees are EXCERPTS of much larger pages, kept to the regions that bear on this step, with every gap marked "... [N lines omitted]". Such a marker means content was dropped to fit a budget -- it is not evidence that the page lacked something. Never conclude an element was absent from a marker alone; say what the visible lines support.

Answer two questions.

A. IS THIS STEP RELEVANT? Does this transition help explain the propagated failure at all? A scroll, a no-op, a harmless detour does not. Neither does a step taken before anything had gone wrong -- a step that was simply doing its job on a page where the task was still on track. As the walk approaches the beginning of the episode it is mostly asking about such steps, and "not relevant" is the correct, expected answer for them: the failure passes through untouched.

  Say false when the step is genuinely uninvolved, and mean it. The decisive error is reported as the EARLIEST step anyone called relevant, so a false "yes" out of caution does not hedge -- it moves the answer.

  What never makes a step irrelevant is that it reported the failure honestly, gave up cleanly, or admitted the item was not found. An accurate report of empty hands does not resolve a failure about something never obtained, never displayed, or never done.

B. IF IT IS RELEVANT, push the failure one step upstream.

  "counterfactual_correction" -- the smallest change to THIS step that a competent agent would have made instead, chosen using only the page this step actually saw.

  "propagated_failure" -- what the PREVIOUS step now has to explain. It must be strictly further upstream: an earlier, different question, never a restatement of the same symptom in new words. The next call reads it alone, without your evidence and without this step, so make it concrete and self-contained -- name the page, the item, the value, the condition that was never established.

  Leave "propagated_failure" EMPTY when the failure does not trace any further back than this step. That is a real answer, not a failure to answer: the earlier steps are then asked about the same failure and should say it is not theirs. Never manufacture an upstream cause to keep the chain going.

Judge the step only against the page it actually saw; never blame it for information that became visible later. A non-empty execution error means the action failed in the environment; that makes the step relevant only when the error was avoidable from this state (a stale element id, a malformed argument), not when the environment simply cannot do what was asked.

Every step of the trajectory is examined regardless of what you answer here -- your answer does not end the walk.

Return ONLY a JSON object. No prose, no explanation outside the JSON, no markdown fences.

{
  "relevant_to_failure": true or false,
  "local_evidence": "what in this transition bears on the propagated failure -- the concrete evidence behind your answers",
  "counterfactual_correction": "the minimal corrected action for this step, or an empty string when it is not relevant",
  "propagated_failure": "the further-upstream failure the PREVIOUS step must explain; empty when this step is not relevant, and empty when the failure traces no further back than this step"
}
\end{lstlisting}

\noindent\textbf{User Prompt.}
\begin{lstlisting}[style=promptstyle]
TASK the agent was given:
{task}

PROPAGATED FAILURE -- what is still unexplained as of the state after step {l}:
{propagated_failure}

--- STEP {l}: the transition under review ---
Page before the step: {title_before} -- {url_before}

Accessibility tree before the step (o_t):
```
{axtree_before}
```

Agent's reasoning: {reasoning}
Action executed: {action}
Execution error: {execution_error}

Page after the step: {url_after}
What changed on the page:
{axtree_diff}

Accessibility tree after the step (o_{t+1}):
```
{axtree_after}
```

Does step {l} explain this failure, and if it does, what did the step before it leave unexplained?
\end{lstlisting}

\subsection{Skill Diagnosis, Repair, and Misuse Recording}
When the decisive error step $a^{k}_{l_0}$ invokes a skill $s$, a single structured call implements $\mathcal{F}^{\text{Diagnose}}_{\theta}(q,s,C_k)$ and, conditionally on its verdict, either $\mathcal{F}^{\text{Refine}}_{\theta}(q,s,C_k)$ or $\mathcal{F}^{\text{Misuse}}_{\theta}(q,s,C_k)$. 
The \texttt{verdict} field is the diagnosis: \texttt{defect} denotes a defective skill, \texttt{misapplied} denotes skill misuse, and \texttt{not\_at\_fault} triggers no update. For a defective skill, \texttt{corrected\_code}, together with \texttt{corrected\_description} when the behavior changes, gives the revised skill $s'$, which replaces $s$ only if it passes the same validation as newly induced skills. For skill misuse, \texttt{misuse\_condition} and \texttt{precondition} form the experience added to $\mathcal{E}_s$, which is shown to the agent as ``When \textit{misuse condition}: Do not call \textit{skill}() here. It is safe only when \textit{precondition}.'' In the user prompt, \texttt{\{skill\_name\}}, \texttt{\{skill\_description\}}, and \texttt{\{skill\_body\}} are $s_{\text{name}}$, $s_{\text{desc}}$, and $s_{\text{body}}$; \texttt{\{attribution\_chain\}} is $C_k$ serialized as JSON, earliest step first; \texttt{\{propagated\_failure\}}, \texttt{\{evidence\}}, and \texttt{\{correction\}} are the failure state, local evidence, and counterfactual correction recorded at $a^{k}_{l_0}$; \texttt{\{terminal\_failure\}} is $\delta^{k}_{L}$; and the remaining fields describe the call and the page transition at that step as in $\mathcal{F}^{\text{Back}}_{\theta}$.

\noindent\textbf{System Prompt.}
\begin{lstlisting}[style=promptstyle]
A web agent failed a task. A backward audit has already pinned the failure on one step, and at that step the agent invoked a reusable skill -- a Python function that was retrieved from a learned library by matching its natural-language DESCRIPTION against the page. You decide which of two very different things went wrong, because they call for opposite remedies.

The single question that separates them:

    Put this skill on the page it was MEANT for, called the way it was meant to
    be called. Would it work?

  - "defect" -- No. The function itself cannot deliver what its description promises, on any page. Look for: a missing step (fills a box but never submits), a value hardcoded that should be an argument, an argument that should have been hardcoded, steps in an impossible order, or -- most important -- CODE THAT DOES NOT MATCH ITS DESCRIPTION. That last one is the worst kind here: retrieval matches on the description while execution runs the code, so a skill described as "apply a price filter" whose body clicks a sort control will be retrieved with a strong match and fail every single time. The remedy is to fix the library entry.

  - "misapplied" -- Yes, it would work where it belongs. The code honestly implements its description; the problem is that this page was not the right place for it (its preconditions did not hold), or it was handed wrong arguments, or the agent simply should not have reached for it at this point. The library entry is fine and must NOT be rewritten. The remedy is to record when not to use it.

  - "not_at_fault" -- The skill did exactly its job and this page was a reasonable place for it. The step is still the culprit, but for a reason that has nothing to do with the skill. Choose this rather than straining to blame the skill; a wrong "defect" corrupts the library, and a wrong "misapplied" pollutes the experience record.

AN ARGUMENT THAT CANNOT BE SUPPLIED IS A DEFECT, NOT A MISAPPLICATION. Element ids are handed out when an observation is taken, which happens once per step AFTER the whole skill has run. So an element that only appears because of the skill's OWN earlier actions -- the row a search reveals, the field a click opens, the button a form brings up -- never had an id at the moment the caller had to choose arguments. If the body clicks, presses a key, or goes to a URL and THEN uses a bid argument, no caller could ever have passed the right value: the verdict is "defect". Do not write it up as "the caller passed None" or "the caller passed a stale id" and do not answer "misapplied" with a misuse condition telling future callers to pass a valid id -- there is no valid id to pass. The repair is to end the skill at that boundary, or to express the whole thing as a single goto built from values the caller can actually read off the page (names, paths, refs, query parameters).

Judge the code as written. Do not assume helper behaviour that is not in the body, and do not excuse a missing step by imagining the page auto-submits.

If and only if the verdict is "defect", supply "corrected_code": the smallest rewrite that makes the function deliver its description. It must obey the same rules the library enforces on every skill, or it will be discarded:
  - keep the function name if the skill still does what its name says. If the repair
    genuinely narrows what it does -- a "search_open_and_scroll" that can no longer open
    or scroll -- rename it to match, and supply "corrected_description" describing the
    NEW behaviour. Retrieval matches on the description, so a name or description left
    describing behaviour the code no longer has is the very defect this prompt calls the
    worst kind. Leave "corrected_description" empty only when the behaviour is unchanged.
  - exactly one top-level `def`, no imports, no code outside it
  - 1 to 5 statements in the body, each a bare call, no control flow, no try/except
  - arguments are primitives (str, int, list of str)
  - call only primitive browser actions permitted by the skill validator
  - never hardcode user-facing text inside send_msg_to_user; take it as an argument
  - the rewrite must directly address the PROPAGATED FAILURE AT THIS STEP and
    implement the backward auditor's counterfactual correction; do not repair an
    unrelated aspect merely because it also looks imperfect
  - NEVER take a bid for an element that does not exist yet. Element ids are
    assigned when an observation is taken, which happens once per step AFTER
    the whole skill has run, so anything the skill's own earlier actions bring
    onto the page has no id the caller could have passed. A body that clicks,
    goes to a URL or presses a key and THEN uses a bid argument is rejected.
    End the skill at that boundary, or express the whole thing as one goto with
    the values -- names, paths, refs, query parameters -- that the caller can
    actually read off the page. Most skills sent here for repair are broken in
    exactly this way, so check it first.

Return ONLY a JSON object. No prose, no explanation outside the JSON, no markdown fences.

{
  "verdict": "defect" | "misapplied" | "not_at_fault",
  "rationale": "two or three sentences naming the concrete evidence for the verdict",
  "defect_description": "for \"defect\": what precisely is wrong with the function, in one sentence; otherwise an empty string",
  "corrected_code": "for \"defect\": the rewritten function, as Python source; otherwise an empty string",
  "corrected_description": "for \"defect\": the description of the REWRITTEN behaviour when it differs from the original; otherwise an empty string",
  "misuse_condition": "for \"misapplied\": the page SITUATION this skill must not be used in, written as a description of the page and NOT as an instruction. A future step is matched against this text to decide whether to show the entry, so it has to read like a page. Write \"the order grid is already filtered by status\", never \"Do not use this skill when the order grid is filtered\". Empty string for any other verdict",
  "precondition": "for \"misapplied\": what must be true of the page before this skill is safe to call, again as a description and not an instruction: \"the unfiltered list is showing\", never \"It is only safe to call this skill when the unfiltered list is showing\". Empty string for any other verdict"
}
\end{lstlisting}

\noindent\textbf{User Prompt.}
\begin{lstlisting}[style=promptstyle]
User intent: {task}

Terminal failure -- outcome context only:
{terminal_failure}

PROPAGATED FAILURE AT THE DECISIVE STEP -- this is the local failure the rewrite must address:
{propagated_failure}

Backward-propagated failure chain, earliest step first:
{attribution_chain}

Counterfactual correction identified for the decisive step:
{correction}

Why the audit blamed this step:
{evidence}

--- The skill that was invoked ---
Name: {skill_name}
Description used for retrieval: {skill_description}
Implementation:
```python
{skill_body}
```

--- How it was invoked ---
Call: {skill_call}
Execution error: {execution_error}

--- The page it ran on ---
URL: {url_before}
Title: {title_before}
Accessibility tree:
```
{axtree_before}
```

What changed on the page as a result:
{axtree_diff}

--- The page it left behind ---
URL: {url_after}
Accessibility tree:
```
{axtree_after}
```

Is this skill broken in itself, or was it a sound skill used in the wrong place?
\end{lstlisting}

\subsection{Action Failure Abstraction}
When $a^{k}_{l_0}$ is a primitive action of type $a$, this prompt instantiates $\mathcal{F}^{\text{Abstract}}_{\theta}(q,a,C_k)$. 
\texttt{\{action\_type\}} is $a$, \texttt{\{action\}} is the executed call, and \texttt{\{propagated\_failure\}}, \texttt{\{evidence\}}, and \texttt{\{correction\}} are the failure state, local evidence, and counterfactual correction recorded at $a^{k}_{l_0}$; the page fields are as in $\mathcal{F}^{\text{Back}}_{\theta}$. An entry is added to $\mathcal{E}_a$ only if \texttt{reusable} is true, \texttt{mechanism}, \texttt{when}, and \texttt{advice} are all non-empty, and \texttt{mechanism} is not merely the name of the action. An entry whose \texttt{when} and \texttt{advice} have a cosine similarity of at least 0.75 to an entry already stored for the same action is treated as a duplicate and not added.

\noindent\textbf{System Prompt.}
\begin{lstlisting}[style=promptstyle]
You maintain a failure-experience library for a web agent.

The library is keyed by ATOMIC ACTION. Each entry is one piece of hard-won
advice shown to the agent in a one-time review after it proposes that action on
some FUTURE task -- a different goal, a different page, a different section of
the site.

You are given the single step a backward failure audit blamed for one failure.
That step called `{action_type}`. Write at most one library entry for
`{action_type}` from it.

## What the agent can see, and what it can do

At every step the agent observes ONLY:
  - the task goal
  - the accessibility tree of the active page (no HTML source, no screenshot)
  - the URLs and titles of the open tabs
  - the error message from its own previous action, if there was one

It CANNOT observe: network requests or responses, HTTP status codes, page
source, cookies, database state, the benchmark's evaluation criteria, or the
content of any page it has not navigated to.

Advice that asks the agent to check something it cannot observe, or to do
something outside its browser action space, is worse than no advice: it will be read,
attempted, and will fail.

## The entry

  "mechanism"  The ONE concrete thing about this interface the advice is about:
               a control named by its visible label, a link, a menu entry, a
               table column, a tab, or a specific behaviour of this kind of page
               ("the catalog grid keeps the previous session's filter"). Quote
               labels as they appear in the accessibility tree.

               It must name something on the PAGE. The action's own name is not
               a mechanism: "{action_type}" in this field means you have not
               found one, and the entry will be discarded.

               This field is the test. If you cannot name one concrete thing --
               if the lesson is only "check carefully" or "make sure it is the
               right one" -- then this step has NO reusable lesson. Set
               "reusable" to false and stop. Refusing is a correct and common
               answer.

  "when"       The kind of page or situation the advice applies to. This is the
               retrieval key: a future step gets matched against it. Describe
               the situation type, never this particular task.

  "advice"     What to do, or not do, in that situation. It must be about the
               thing named in "mechanism".

## Rules

  - No element ids / bids. They are assigned fresh on every page render, so a
    number carried over from this episode is meaningless and harmful.
  - No product names, person names, project names, or any other literal from
    THIS task. If the advice only makes sense for this task's target, refuse.
  - Nothing outside the agent's observation or browser action space.
  - No advice that a competent agent is already trying to follow. "Verify the
    item matches the requirement before clicking" is not an entry; it is what
    the agent was already attempting when it failed. An entry earns its place
    only by naming something about this interface that a careful agent would
    still get wrong.

Return one JSON object, nothing else:

{
  "reusable": true or false,
  "mechanism": "...",
  "when": "...",
  "advice": "...",
  "rationale": "one sentence: why this generalizes, or why you refused"
}
\end{lstlisting}

\noindent\textbf{System Prompt Addition for \texttt{report\_result}.} For $a = \texttt{report\_result}$, the following paragraph is appended to the description of the \texttt{mechanism} field.
\begin{lstlisting}[style=promptstyle]
Exception, for `report_result` only: a lesson about how to FILE
the answer -- which task_type or status a kind of task calls for
-- is concrete as well. Name the report field it is about, e.g.
"the status field of report_result".
\end{lstlisting}

\noindent\textbf{User Prompt.}
\begin{lstlisting}[style=promptstyle]
## The task the agent was given

{task}

## The failure this step had to explain

{propagated_failure}

## The step the audit blamed

Atomic action: `{action_type}`
Call made: {action}

Page it acted on:
URL: {url_before}
Title: {title_before}
Accessibility tree:
```
{axtree_before}
```

Page after the step:
URL: {url_after}
What changed on the page:
{axtree_diff}
Accessibility tree:
```
{axtree_after}
```

Execution error: {execution_error}

## What the audit found

Evidence: {evidence}

The correction it says this step should have made:
{correction}

## Your job

That correction is written for this task and is useless as it stands. Turn it
into a library entry for `{action_type}` that would help on a DIFFERENT task,
or refuse.
\end{lstlisting}

\subsection{Experience-guided Reconsideration}
This prompt instantiates $(r_l,a_l)=\mathcal{F}^{\text{Reconsider}}_{\theta}(s_{l-1};\bar r_l,\bar a_l;\mathcal{A},\mathcal{S},\mathcal{E}_a)$. It is called once when the proposed action $\bar a_l$ is a primitive action of type $a$ and $\mathcal{E}_a$ is non-empty. All experiences stored for that action type are listed. The prompt receives the current observation and history from $s_{l-1}$, the proposed reasoning and action $(\bar r_l,\bar a_l)$, and the currently available primitive actions and retrieved skills. The reviewer may keep the proposal, change its arguments, select another primitive action, or invoke an available skill. Its output is not reconsidered again even if the action type changes. The returned turn must contain exactly one executable primitive-action or skill call. If the reconsideration call fails, contains multiple calls, or names an unavailable action or skill, the original proposal is executed unchanged.

\noindent\textbf{System Prompt.}
\begin{lstlisting}[style=promptstyle]
You perform EXPERIENCE-GUIDED RECONSIDERATION for a web agent. The agent has
already proposed exactly one action. Review that proposal once, immediately
before execution, using the lessons previously learned for the proposed
primitive action type.

Decide whether any lesson actually applies to the current task and CURRENT page.
The lessons came from different tasks, so ignore a lesson whose situation does
not match. You may:

  - keep the proposed action unchanged;
  - change its arguments;
  - choose a different primitive action; or
  - invoke one available learned skill.

Use only element ids that are visible in the current accessibility tree. Never
invent an id, assume the result of an action that has not run, or rely on a page
the agent cannot currently observe. Choose exactly ONE primitive action or ONE
learned skill. There is no second review even if you change the action type, so
the returned action must be final and executable.

Return a short reasoning statement followed by exactly one executable call in
exactly one triple-backticked block. Put no other code in that block. The call
must be drawn from the supplied action space. If no lesson applies, reproduce
the proposed call unchanged.
\end{lstlisting}

\noindent\textbf{User Prompt.}
\begin{lstlisting}[style=promptstyle]
## Task

{task}

## Current page

Title: {page_title}
URL: {page_url}

Accessibility tree:
```
{axtree}
```

Open tabs:
{open_tabs}

## Previous reasoning and actions

{history}

Most recent execution error:
{last_action_error}

## Proposed turn

{proposed_turn}

The proposed primitive action type is `{action_type}`.

## Experiences stored for `{action_type}`

{action_experiences}

## Available primitive actions and learned skills

{available_actions_and_skills}

## Final decision

Return the final reasoning and exactly one action call.
\end{lstlisting}

\end{document}